\documentclass[letterpaper]{article} % DO NOT CHANGE THIS
\usepackage{aaai2027}  % DO NOT CHANGE THIS
\usepackage[hyphens]{url}  % DO NOT CHANGE THIS
\usepackage{graphicx} % DO NOT CHANGE THIS
\usepackage{natbib}  % DO NOT CHANGE THIS AND DO NOT ADD ANY OPTIONS TO IT
\let\originalbibliographystyle\bibliographystyle
\renewcommand{\bibliographystyle}[1]{\originalbibliographystyle{aaai2027-citationorder}}
\usepackage{caption} % DO NOT CHANGE THIS AND DO NOT ADD ANY OPTIONS TO IT
\usepackage{algorithm}
\usepackage{multirow}
\usepackage{amsmath}

\usepackage{algpseudocode}
\usepackage{amssymb,amsthm,bm,mathtools}
\usepackage[table]{xcolor}
\usepackage{makecell}
\usepackage{booktabs}
\usepackage{xspace}
\usepackage{newfloat}
\usepackage{listings}
\DeclareCaptionStyle{ruled}{labelfont=normalfont,labelsep=colon,strut=off} % DO NOT CHANGE THIS

\usepackage{colortbl, array}

\definecolor{oursblue}{RGB}{235,243,255}
\newcommand{\gain}[1]{{\color[RGB]{15,130,94}\scriptsize$\uparrow$#1}}
\newcommand{\loss}[1]{{\color[RGB]{190,75,35}\scriptsize$\downarrow$#1}}
\newcommand{\same}{{\color{gray}\scriptsize$\pm$0.0}}
\newcommand{\sco}[2]{#1\,#2}          % score + inline delta
\newcommand{\bsco}[2]{\textbf{#1}\,#2} % bold best score + delta
\newcommand{\base}[1]{{\color{gray}#1}}% base score (no delta)

\newcommand{\Rset}{\mathcal{R}}
\newcommand{\Fset}{\mathcal{F}}
\newcommand{\Zset}{\mathcal{Z}}
\newcommand{\argmax}{\operatorname*{arg\,max}}
\newcommand{\argmin}{\operatorname*{arg\,min}}
\newcommand{\softmax}{\operatorname{softmax}}

\floatstyle{ruled}
\newfloat{listing}{tb}{lst}{}
\floatname{listing}{Listing}

\usepackage{booktabs}

\title{Minimum-Sufficient Decoding for Hallucination Mitigation in Audio-Visual LLMs}
\author{
    Fuyao Zhang\textsuperscript{\rm 1} Wei Yang Bryan Lim\textsuperscript{\rm 1}\\
}
\affiliations{
    \textsuperscript{\rm 1}Nanyang Technological University, College of Computing and Data Science, Singapore\\
    \{fuyao.zhang, bryan.limwy\}@ntu.edu.sg
}

\newcommand{\method}{\textsc{MSD}\xspace}

\begin{document}

\maketitle

\begin{abstract}
Audio-visual large language models answer every question under the joint audio-visual condition, even when the question is answerable from audio alone or from video alone. We characterize the resulting failure as a \emph{modality-condition mismatch}: a condition broader than necessary admits \emph{surplus-modality interference}, whereas a condition reduced too aggressively causes \emph{joint-relation loss}. Because the two failures call for opposite interventions, a fixed conditioning policy cannot avoid both. We propose \textbf{Minimum-Sufficient Decoding} (\method), a training-free framework that chooses the modality condition supplied to the final answer-generation pass of a single frozen model. \method first estimates a model-induced belief over the question's modality requirement, then applies an asymmetric risk rule that keeps the joint condition whenever reduction is judged unsafe. When reduction is admissible, \method selects an approximately minimum-sufficient condition from audio-only, video-only, and joint candidates, and rejects audio-only choices that the backbone cannot support reliably. \method adds no trainable parameters, never combines or edits answer-token logits, and costs two constrained single-token passes on top of one ordinary generation pass. Across three frozen audio-visual backbones and two hallucination benchmarks, \method raises overall accuracy over Full-AV decoding by up to 12.2 points on CMM and 9.2 points on AVHBench, and outperforms the strongest inference-time baseline on every backbone-benchmark pair.
\end{abstract}

\section{Introduction}

Multimodal large language models (MLLMs) support unified reasoning over visual scenes, acoustic events, and their cross-modal relationships~\cite{Han_2024_CVPR,zhang2023videollama,sun2024videosalmonn,han2023imagebind,maazetal2024video,linetal2024video}. Standard inference nevertheless supplies the complete audio-visual input to every question, regardless of which modalities the question actually needs. This fixed policy implicitly assumes that an additional modality is always beneficial, or at least harmless. In practice, a frozen MLLM may not reliably ignore an irrelevant modality: a salient object in the video can override the sound that is present, while an acoustic prior can induce content that is absent from the visual stream. The joint audio-visual condition is therefore not uniformly the most reliable basis for generation. Input handling also raises privacy and security concerns in computer-use agents~\cite{zhang2025dualtapdualtaskadversarialprotector,zhang2026synchaininducingcomputeruseagent}.

The appropriate modality condition is question-dependent. An audio-attribute question such as ``What instrument is playing?'' is answerable from the audio stream alone, and the visual stream contributes only correlated and potentially misleading cues~\cite{gunjal2024detectingpreventinghallucinationslarge, li2023evaluatingobjecthallucinationlarge}. A visual-attribute question is likewise answerable from video alone and can be distracted by unrelated audio. In contrast, a joint-dependent question such as ``Does the sound correspond to the action on the screen?'' turns on the relationship between the two streams, so removing either one leaves the answer underdetermined. The same joint condition can thus be excessive for one question and indispensable for another.

\begin{figure}[t]
\centering
\includegraphics[width=\linewidth]{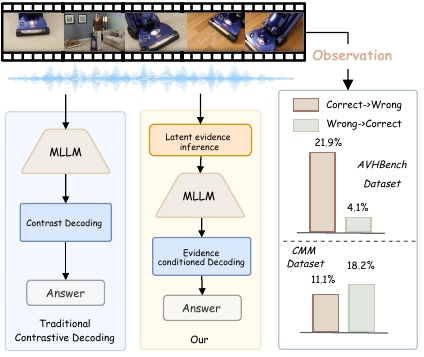}
\caption{
\textbf{An additional modality is not monotonically beneficial.}
Moving the decoding condition from video-only to joint audio-visual can either correct an initially wrong prediction or corrupt an already correct one, and the two directions do not cancel out. This bidirectional effect motivates question-dependent selection of the modality condition.
}
\label{fig:motivation}
\end{figure}

Figure~\ref{fig:motivation} illustrates this bidirectional effect through a controlled intervention on the condition. On CMM~\cite{NEURIPS2025_9b0b18a7}, moving from video-only to joint audio-visual corrects 18.2\% of initially wrong predictions but corrupts 11.1\% of predictions that were already correct. On AVHBench~\cite{sungbin2025avhbenchcrossmodalhallucinationbenchmark} the harmful direction dominates: 21.9\% of initially correct predictions become wrong, against only 4.1\% corrected. An additional modality is therefore neither uniformly helpful nor uniformly distracting. Its effect depends on whether it supplies information the question requires or introduces surplus cues that displace an already sufficient condition.

Existing training-free approaches mitigate hallucination predominantly by recalibrating the answer distribution. Visual Contrastive Decoding (VCD) contrasts predictions obtained from original and distorted visual inputs~\cite{leng2024vcd}. AVCD builds audio-visual contrastive branches by masking attention-selected modalities~\cite{jung2025avcd}, and MAD estimates modality relevance and uses it to weight several modality-specific branches~\cite{chung2026madmodalityadaptivedecodingmitigating}. These methods act after every candidate condition has already been encoded and fused; none of them commits the final generation pass to a single question-matched condition. That distinction matters, because modality reduction is not uniformly safe: it can strip a distracting cue from an attribute question, and it can also delete the cross-modal relation that a joint-dependent question requires.

We formulate this challenge as a \emph{modality-condition mismatch}. A condition broader than necessary may cause \emph{surplus-modality interference}, whereas a condition that removes required information may cause \emph{joint-relation loss}. The two failures demand opposing interventions: the former favors reduction, the latter favors conservative preservation of the joint condition. We address them jointly with \method, a training-free hierarchical decision procedure that selects the condition used for final answer generation. \method first estimates a question-level modality-requirement belief from constrained first-token scores. It then applies asymmetric risk arbitration: when reduction is judged unsafe the joint condition is enforced, and otherwise the model selects an approximately minimum-sufficient condition from the supported candidates. A selective rejection rule removes audio-only choices the backbone cannot support reliably, and the answer is produced by ordinary autoregressive decoding under the selected condition. Our contributions are as follows.

\begin{itemize}
    \item We identify modality-condition mismatch as a source of audio-visual hallucination and separate it into two complementary failures, surplus-modality interference and joint-relation loss, which no fixed conditioning policy can avoid simultaneously.
    \item We propose \method, a training-free and safety-first framework that uses a single frozen MLLM to estimate the question-specific modality requirement, restrict unsafe reductions, and select an approximately minimum-sufficient condition before the final answer-generation pass. \method leaves answer-token logits untouched and adds only two constrained single-token passes.
    \item Experiments on three frozen audio-visual backbones and two hallucination benchmarks show consistent gains over Full-AV decoding and over representative inference-time baselines. Mechanism analyses attribute the gains to selective modality reduction on CMM and to conservative joint-condition preservation on AVHBench.
\end{itemize}

\section{Related Work}
\subsection{Audio-Visual Large Language Models}
\label{sec:related_avllms}

Audio-visual large language models extend video-language systems by grounding language generation jointly in visual frames and acoustic signals. Video-LLaMA~\cite{zhang2023videollama} connects frozen visual and audio encoders to an LLM through dedicated Q-Formers for instruction-following video understanding. VideoLLaMA~2~\cite{cheng2024videollama2} strengthens spatial-temporal modeling with an STC connector and adds a jointly trained audio branch. video-SALMONN~\cite{sun2024videosalmonn} incorporates speech, acoustic events, music, and visual sequences through a multi-resolution causal Q-Former, and video-SALMONN~2~\cite{tang2025videosalmonn2} improves audio-visual captioning quality through preference optimization. Qwen2.5-Omni~\cite{xu2025qwen25omni} supports streaming audio-visual understanding through time-aligned multimodal positional encoding and end-to-end text-and-speech generation. These models substantially advance unified audio-visual perception, but their reliability degrades when one modality carries information that is irrelevant to the question. The need to select decision-relevant evidence also arises in omni-modal and personalized GUI agents~\cite{zhang2026focusedomnimodalguiagents,zhang2026relevancedoesimplyapplicability}.

\subsection{Inference-Time Hallucination Mitigation}
\label{sec:related_hallucination}

Hallucination mitigation has been studied mainly in vision-language models and, more recently, in audio-visual models. AVHBench~\cite{kim2024avhbench} shows that audio-visual LLMs frequently hallucinate when reasoning about subtle cross-modal relationships. Visual Contrastive Decoding~\cite{leng2024vcd} contrasts output distributions from original and distorted images to reduce reliance on language priors. OPERA~\cite{huang2024opera} penalizes over-trusted summary tokens and reallocates decoding when visual information is neglected. HALC~\cite{chen2024halc} combines focal visual grounding with contrastive beam search to reduce object hallucination without additional training. AVCD~\cite{jung2025avcd} extends contrastive decoding to audio-visual inputs by masking attention-selected modalities to construct perturbed branches. MAD~\cite{chung2026madmodalityadaptivedecodingmitigating} queries the model for modality relevance and uses the resulting probabilities to weight modality-specific contrastive branches.

All of these methods correct token distributions after the candidate modalities have been encoded and fused, and they generate the answer from a combination of several branches. \method occupies a different position in the pipeline: it decides which modalities enter the single generation pass, keeps the joint condition whenever reduction may remove a required cross-modal relation, and leaves the answer distribution itself unmodified.

\section{Problem Formulation}
\label{sec:problem}

\paragraph{Setting.}
Given a question $q$, an audio stream $a$, and a visual stream $v$, a frozen audio-visual model $M_{\theta}$ generates an answer $y$. We call an input configuration supplied to $M_{\theta}$ a \emph{modality condition} and consider the candidate set
\begin{equation}
\Rset=\{a,v,av\},
\quad
x_a=a,\quad x_v=v,\quad x_{av}=(a,v),
\label{eq:conditions}
\end{equation}
denoting audio-only, video-only, and joint audio-visual conditioning. Standard \emph{Full-AV decoding} applies the same joint condition to every question:
\begin{equation}
\hat{y}_{\mathrm{full}}
=
\argmax_{y\in\mathcal{Y}}
p_{\theta}(y\mid q,x_{av}).
\label{eq:fullav}
\end{equation}
This fixed policy over-conditions questions that a single modality already answers, while remaining necessary for questions that depend on an audio-visual relation.

\paragraph{Operational modality requirement.}
We represent the latent modality requirement of a question by $Z\in\Zset=\{A,V,J\}$, where $A$ and $V$ indicate that audio-only and video-only are the preferred unimodal conditions and $J$ indicates that the joint condition is necessary. The corresponding target condition is
\begin{equation}
r_Z=
\begin{cases}
a,  & Z=A,\\
v,  & Z=V,\\
av, & Z=J.
\end{cases}
\label{eq:rz}
\end{equation}
These states are defined operationally, relative to the candidate set $\Rset$ and the frozen backbone $M_{\theta}$, rather than as intrinsic properties of a sample. A \emph{minimum-sufficient condition} is accordingly the lowest-complexity candidate in $\Rset$ that $M_{\theta}$ judges adequate for the question; \method approximates such a decision and claims no information-theoretic sufficiency or uniqueness.

\paragraph{Asymmetric cost.}
Selecting $av$ when a unimodal condition is adequate incurs an over-conditioning cost $C_{\mathrm{sur}}$ through surplus-modality interference. Selecting a reduced condition when $Z=J$ incurs an under-conditioning cost $C_{\mathrm{def}}$ through joint-relation loss. We adopt the safety-first assumption
\begin{equation}
C_{\mathrm{def}}>C_{\mathrm{sur}},
\label{eq:asym}
\end{equation}
because a modality excluded from the final generation pass cannot be recovered within that pass, whereas a retained but unnecessary modality only biases the prediction.

\paragraph{Risk-minimizing conditioning.}
The ideal condition minimizes the expected cost under the latent requirement:
\begin{equation}
r^{\star}(q)
=
\argmin_{r\in\Rset}
\mathbb{E}_{Z\sim P(Z\mid q)}
\left[C(r,Z)\right].
\label{eq:ideal-risk}
\end{equation}
Neither $Z$ nor a calibrated $P(Z\mid q)$ is available at inference time. Our goal is to approximate Eq.~\eqref{eq:ideal-risk} using only constrained token scores from the same frozen model, without additional training and without modifying answer-token logits.

\section{Method}
\label{sec:method}

\subsection{Overview}
\method approximates Eq.~\eqref{eq:ideal-risk} through four stages. \emph{Latent Requirement Inference} estimates a model-induced belief over the requirement states. \emph{Asymmetric Risk Arbitration} decides whether reduced conditions are admissible at all, and enforces the joint condition when they are not. \emph{Minimum-Condition Selection} ranks the admissible candidates. \emph{Selective Condition Rejection} removes audio-only choices the backbone cannot support. The complete decision is
\begin{equation}
\hat{r}(q)
=
\argmax_{r\in\Fset(q)} p^{\mathrm{sel}}_r,
\label{eq:unified-decision}
\end{equation}
where $\Fset(q)\subseteq\Rset$ is the final admissible set and $p^{\mathrm{sel}}_r$ is the model-induced belief that $r$ is the preferred approximately minimum-sufficient candidate. Throughout, $p^{\mathrm{req}}$ and $p^{\mathrm{sel}}$ are normalized selection scores, not calibrated probabilities that a condition is objectively sufficient.

\begin{figure*}[t]
    \centering
    \includegraphics[width=1.0\linewidth]{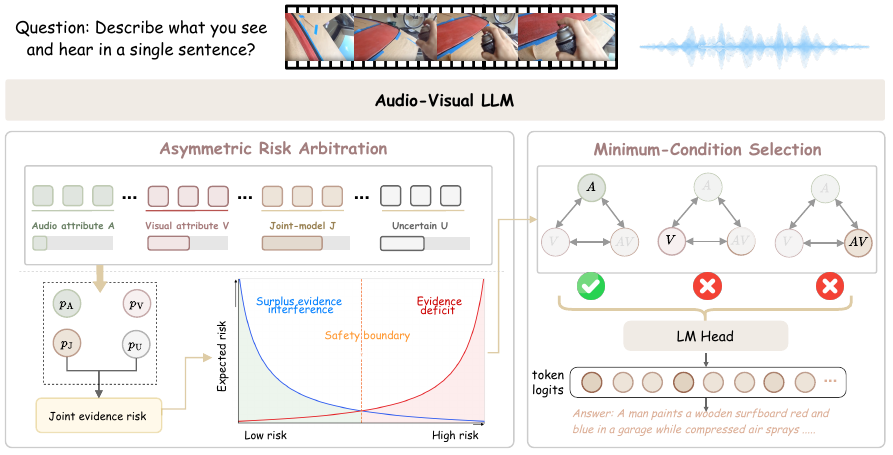}
    \caption{\textbf{Overview of \method.} The frozen audio-visual LLM first estimates a question-level requirement belief from constrained first-token scores. Asymmetric risk arbitration keeps the joint audio-visual condition when reduction is judged unsafe. Otherwise the model selects an approximately minimum-sufficient condition from the supported candidates, rejects unreliable audio-only choices, and performs ordinary autoregressive generation under the selected condition.}
    \label{fig:method}
\end{figure*}

\subsection{Latent Requirement Inference}
\label{sec:req-inference}

Some questions do not admit a confident requirement judgment, so we extend the state space of Eq.~\eqref{eq:rz} with an uncertainty state $U$:
\begin{equation}
\widetilde{\Zset}=\{A,V,J,U\}.
\label{eq:extended-z}
\end{equation}
A requirement prompt $\pi_{\mathrm{req}}(q)$ constrains the first generated token to the label set $\mathcal{T}_{\mathrm{req}}=\{t_A,t_V,t_J,t_U\}$. Let $\ell_{\theta}(t_k\mid\pi_{\mathrm{req}}(q))$ denote the first-token logit of label token $t_k$. The requirement belief is
\begin{equation}
p^{\mathrm{req}}_k
=
\frac{\exp\!\left(\ell_{\theta}(t_k\mid\pi_{\mathrm{req}}(q))/\beta_{\mathrm{req}}\right)}
{\sum_{j\in\widetilde{\Zset}}
\exp\!\left(\ell_{\theta}(t_j\mid\pi_{\mathrm{req}}(q))/\beta_{\mathrm{req}}\right)},
\quad k\in\widetilde{\Zset},
\label{eq:req-belief}
\end{equation}
where the temperature $\beta_{\mathrm{req}}>0$ controls the sharpness of the scores. Restricting the output to a closed label set removes the variability of free-form self-assessment and yields directly comparable scores from the same model that will generate the answer. This stage estimates whether allowing reduction may remove required information; it does not select the final condition.

\subsection{Asymmetric Risk Arbitration}
\label{sec:risk-arbitration}

We summarize the joint-dependency risk of a question as
\begin{equation}
\rho_J(q)=p^{\mathrm{req}}_J+\lambda\,p^{\mathrm{req}}_U,
\qquad \lambda\in[0,1],
\label{eq:joint-risk}
\end{equation}
where $\lambda$ controls how much of the uncertain mass is charged to the risk of harmful reduction. Enforcing the joint condition incurs surplus cost when joint information is unnecessary, while permitting reduction incurs deficit cost when a joint relation is required:
\begin{equation}
R_{\mathrm{joint}}(q)=C_{\mathrm{sur}}\bigl(1-\rho_J(q)\bigr),
\quad
R_{\mathrm{reduce}}(q)=C_{\mathrm{def}}\,\rho_J(q).
\label{eq:two-risks}
\end{equation}
If $\rho_J$ were calibrated, the joint condition would be preferred exactly when
\begin{equation}
\rho_J(q)
\geq
\frac{C_{\mathrm{sur}}}{C_{\mathrm{sur}}+C_{\mathrm{def}}},
\label{eq:theoretical-threshold}
\end{equation}
and the asymmetry of Eq.~\eqref{eq:asym} places this boundary below $1/2$, so ties fall to the joint condition. Because constrained token scores are model-induced beliefs rather than calibrated probabilities, \method replaces the right-hand side with an explicit threshold $\tau$. Let $\Omega\subseteq\Rset$ be the conditions supported by the current backbone, with $av\in\Omega$. The risk-admissible set is
\begin{equation}
\Fset_{\mathrm{risk}}(q)
=
\begin{cases}
\{av\}, & \rho_J(q)\geq\tau,\\
\Omega, & \rho_J(q)<\tau.
\end{cases}
\label{eq:risk-set}
\end{equation}
A high joint-dependency risk therefore makes the joint condition mandatory; otherwise every supported candidate remains available.

\subsection{Minimum-Condition Selection}
\label{sec:condition-selection}

When reduction is admissible, \method asks the frozen model which candidate is the least informative one it expects to be sufficient. A selection prompt $\pi_{\mathrm{sel}}(q)$ constrains the first generated token to $\mathcal{T}_{\mathrm{sel}}=\{t_a,t_v,t_{av}\}$, and the selection belief is
\begin{equation}
p^{\mathrm{sel}}_r
=
\frac{\exp\!\left(\ell_{\theta}(t_r\mid\pi_{\mathrm{sel}}(q))/\beta_{\mathrm{sel}}\right)}
{\sum_{r'\in\Rset}
\exp\!\left(\ell_{\theta}(t_{r'}\mid\pi_{\mathrm{sel}}(q))/\beta_{\mathrm{sel}}\right)},
\quad r\in\Rset,
\label{eq:sel-belief}
\end{equation}
with temperature $\beta_{\mathrm{sel}}>0$. The two beliefs answer different questions and are not interchangeable: $p^{\mathrm{req}}$ determines whether reduction is safe, while $p^{\mathrm{sel}}$ ranks candidates inside the decision space that arbitration has already fixed.

\subsection{Selective Condition Rejection}
\label{sec:rejection}

An admissible candidate must also be reliable for the current backbone. Audio-only conditioning is the fragile case in practice, because a backbone with a weak audio branch can assign it a high score while being unable to answer from audio. \method therefore rejects the audio-only candidate when its selection belief falls below an acceptance threshold $\gamma_a$:
\begin{equation}
\Fset(q)
=
\begin{cases}
\Fset_{\mathrm{risk}}(q)\setminus\{a\},
& a\in\Fset_{\mathrm{risk}}(q)\ \text{and}\ p^{\mathrm{sel}}_a<\gamma_a,\\
\Fset_{\mathrm{risk}}(q), & \text{otherwise}.
\end{cases}
\label{eq:final-set}
\end{equation}
The selected condition follows as
\begin{equation}
\hat{r}(q)
=
\begin{cases}
 av, & \Fset_{\mathrm{risk}}(q)=\{av\},\\
 \displaystyle\argmax_{r\in\Fset(q)}p^{\mathrm{sel}}_r,
 & \text{otherwise}.
\end{cases}
\label{eq:final-condition}
\end{equation}
Equation~\eqref{eq:final-condition} ties the stages together: arbitration fixes the decision space, selection ranks what remains, and rejection removes a candidate known to be unreliable.

\subsection{Conditioned Answer Generation}
\label{sec:generation}

The selected condition determines the input to the final pass, and \method then performs ordinary autoregressive decoding:
\begin{equation}
\hat{y}
=
\argmax_{y\in\mathcal{Y}}
\prod_{t=1}^{|y|}
 p_{\theta}\!\left(y_t\mid y_{<t},q,x_{\hat{r}(q)}\right).
\label{eq:final-generation}
\end{equation}
The parameters $\theta$ stay frozen throughout. \method neither combines answer distributions from different conditions nor edits answer-token logits; the only thing it changes relative to Eq.~\eqref{eq:fullav} is the modality condition supplied to the generation pass. Algorithm~\ref{alg:msd} summarizes the procedure.

\begin{algorithm}[t]
\caption{Minimum-Sufficient Decoding (\method)}
\label{alg:msd}
\begin{algorithmic}[1]
\Require frozen model $M_\theta$; sample $(q,a,v)$; supported conditions $\Omega$; parameters $\lambda,\tau,\gamma_a,\beta_{\mathrm{req}},\beta_{\mathrm{sel}}$
\State $p^{\mathrm{req}}\gets\softmax\bigl(\ell_\theta(\mathcal{T}_{\mathrm{req}}\mid\pi_{\mathrm{req}}(q))/\beta_{\mathrm{req}}\bigr)$ \Comment{Eq.~\eqref{eq:req-belief}}
\State $\rho_J\gets p^{\mathrm{req}}_J+\lambda\,p^{\mathrm{req}}_U$ \Comment{Eq.~\eqref{eq:joint-risk}}
\If{$\rho_J\ge\tau$}
    \State $\hat{r}\gets av$ \Comment{preserve the joint relation}
\Else
    \State $p^{\mathrm{sel}}\gets\softmax\bigl(\ell_\theta(\mathcal{T}_{\mathrm{sel}}\mid\pi_{\mathrm{sel}}(q))/\beta_{\mathrm{sel}}\bigr)$ \Comment{Eq.~\eqref{eq:sel-belief}}
    \State $\Fset\gets\Omega$
    \If{$a\in\Fset$ \textbf{and} $p^{\mathrm{sel}}_a<\gamma_a$}
        \State $\Fset\gets\Fset\setminus\{a\}$ \Comment{Eq.~\eqref{eq:final-set}}
    \EndIf
    \State $\hat{r}\gets\argmax_{r\in\Fset}p^{\mathrm{sel}}_r$
\EndIf
\State \Return $\hat{y}$ decoded from $p_\theta(\cdot\mid q,x_{\hat{r}})$ \Comment{Eq.~\eqref{eq:final-generation}}
\end{algorithmic}
\end{algorithm}

\paragraph{Cost.}
\method issues at most two constrained passes that each emit a single token, followed by exactly one generation pass. Its overhead is therefore two prefill computations and is independent of the answer length. Contrastive decoders instead run one full generation pass per branch and combine the resulting distributions, so their cost grows with both the number of branches and the number of generated tokens.

\paragraph{Hyperparameters.}
\method exposes five interpretable scalars and no trainable parameters. The arbitration threshold $\tau$ sets the practical trade-off between over-conditioning and under-conditioning, with a smaller $\tau$ retaining the joint condition more often. The uncertainty coefficient $\lambda$ decides how much ambiguous requirement mass is charged to the higher-cost under-conditioning side. The acceptance threshold $\gamma_a$ controls how much selection belief an audio-only choice must carry. The temperatures $\beta_{\mathrm{req}}$ and $\beta_{\mathrm{sel}}$ control the sharpness of the two beliefs and are fixed at $1$ in all experiments. Sensitivity to $\tau$ is reported in the mechanism analysis.

\begin{table*}[ht]
\centering
\caption{Overall accuracy on CMM and AVHBench. \textbf{Full-AV} is the standard decoding policy that conditions on both modalities for every question; superscript deltas are absolute changes with respect to Full-AV under the same backbone (\textcolor[RGB]{15,130,94}{$\uparrow$} gain, \textcolor[RGB]{190,75,35}{$\downarrow$} drop). VCD* denotes Visual Contrastive Decoding applied to the visual stream, since the original method is defined for vision-language models. On AVHBench, VDAH and ADVH denote video-driven audio hallucination and audio-driven video hallucination, respectively. All values are percentages; best per block in bold.}
\label{tab:main}
\setlength{\tabcolsep}{8pt}
\renewcommand{\arraystretch}{1.2}
\small
\begin{tabular}{ll*{4}{r}*{3}{r}}
\toprule
\multirow{2}{*}{\textbf{Model}} &
\multirow{2}{*}{\textbf{Method}} &
\multicolumn{4}{c}{\textbf{CMM}} &
\multicolumn{3}{c}{\textbf{AVHBench}} \\
\cmidrule(lr){3-6}\cmidrule(lr){7-9}
& &
\makecell{\textbf{Visual}\\\textbf{Dom.}} &
\makecell{\textbf{Audio}\\\textbf{Dom.}} &
\makecell{\textbf{Language}\\\textbf{Dom.}} &
\makecell{\textbf{Overall}\\\textbf{Acc.}} &
\textbf{VDAH} &
\textbf{ADVH} &
\makecell{\textbf{Overall}\\\textbf{Acc.}} \\
\midrule

%% -- VideoLLaMA2.1-7B-AV ---------------------------------------------------
\multirow{5}{*}{\makecell{VideoLLaMA2.1\\-7B-AV}}
& Full-AV
  & \base{71.8} & \base{80.0} & \base{68.8} & \base{73.5}
  & \base{75.7} & \base{79.0} & \base{77.4} \\
& VCD*
  & \sco{71.3}{\loss{0.5}} & \sco{83.3}{\gain{3.3}} & \sco{74.8}{\gain{6.0}} & \sco{76.4}{\gain{2.9}}
  & \sco{66.0}{\loss{9.7}} & \sco{74.8}{\loss{4.2}} & \sco{70.4}{\loss{7.0}} \\
& AVCD
  & \sco{71.8}{\same}      & \sco{84.0}{\gain{4.0}} & \sco{71.5}{\gain{2.7}} & \sco{75.8}{\gain{2.3}}
  & \sco{78.3}{\gain{2.6}} & \sco{80.3}{\gain{1.3}} & \sco{79.3}{\gain{1.9}} \\
& MAD
  & \sco{82.3}{\gain{10.5}} & \sco{84.3}{\gain{4.3}} & \sco{77.5}{\gain{8.7}} & \sco{81.3}{\gain{7.8}}
  & \sco{79.7}{\gain{4.0}}  & \sco{79.1}{\gain{0.1}} & \sco{79.4}{\gain{2.0}} \\
\rowcolor{oursblue}
& \textbf{\method (ours)}
  & \bsco{87.0}{\gain{15.2}} & \bsco{82.0}{\gain{2.0}}  & \bsco{88.0}{\gain{19.2}} & \bsco{85.7}{\gain{12.2}}
  & \bsco{80.0}{\gain{4.3}}  & \bsco{83.3}{\gain{4.3}} & \bsco{81.7}{\gain{4.3}} \\
\midrule

%% -- Qwen2.5-Omni-7B --------------------------------------------------------
\multirow{5}{*}{\makecell{Qwen2.5\\-Omni-7B}}
& Full-AV
  & \base{64.5} & \base{72.3} & \base{81.3} & \base{72.7}
  & \base{73.0} & \base{80.7} & \base{76.9} \\
& VCD*
  & \sco{62.5}{\loss{2.0}} & \sco{71.3}{\loss{1.0}} & \sco{84.5}{\gain{3.2}} & \sco{72.8}{\gain{0.1}}
  & \sco{70.3}{\loss{2.7}} & \sco{77.1}{\loss{3.6}} & \sco{73.7}{\loss{3.2}} \\
& AVCD
  & \sco{66.3}{\gain{1.8}} & \sco{72.8}{\gain{0.5}} & \sco{81.0}{\loss{0.3}} & \sco{73.3}{\gain{0.6}}
  & \sco{75.8}{\gain{2.8}} & \sco{79.7}{\loss{1.0}} & \sco{77.8}{\gain{0.9}} \\
& MAD
  & \sco{76.8}{\gain{12.3}} & \sco{84.3}{\gain{12.0}} & \sco{83.3}{\gain{2.0}} & \sco{81.4}{\gain{8.7}}
  & \sco{78.7}{\gain{5.7}}  & \sco{84.4}{\gain{3.7}} & \sco{81.6}{\gain{4.7}} \\
\rowcolor{oursblue}
& \textbf{\method (ours)}
  & \bsco{85.0}{\gain{20.5}} & \bsco{89.0}{\gain{16.7}} & \sco{80.0}{\loss{1.3}}   & \bsco{84.7}{\gain{12.0}}
  & \bsco{81.2}{\gain{8.2}}  & \bsco{90.9}{\gain{10.2}} & \bsco{86.1}{\gain{9.2}} \\
\midrule

%% -- video-SALMONN 2 --------------------------------------------------------
\multirow{5}{*}{\makecell{video\\-SALMONN~2}}
& Full-AV
  & \base{71.0} & \base{68.8} & \base{55.8} & \base{65.2}
  & \base{60.0} & \base{59.1} & \base{59.6} \\
& VCD*
  & \sco{70.2}{\loss{0.8}} & \sco{69.4}{\gain{0.6}} & \sco{55.3}{\loss{0.5}} & \sco{64.9}{\loss{0.3}}
  & \sco{58.7}{\loss{1.3}} & \sco{60.6}{\gain{1.5}} & \sco{59.7}{\gain{0.1}} \\
& AVCD
  & \sco{67.1}{\loss{3.9}} & \sco{71.0}{\gain{2.2}} & \sco{55.8}{\same}      & \sco{64.6}{\loss{0.6}}
  & \sco{55.0}{\loss{5.0}} & \sco{56.1}{\loss{3.0}} & \sco{55.6}{\loss{4.0}} \\
& MAD
  & \sco{66.5}{\loss{4.5}} & \sco{68.8}{\same}      & \sco{55.3}{\loss{0.5}} & \sco{63.5}{\loss{1.7}}
  & \sco{60.0}{\same}      & \sco{62.1}{\gain{3.0}} & \sco{61.1}{\gain{1.5}} \\
\rowcolor{oursblue}
& \textbf{\method (ours)}
  & \bsco{73.5}{\gain{2.5}} & \bsco{69.8}{\gain{1.0}} & \bsco{55.8}{\same}      & \bsco{66.4}{\gain{1.2}}
  & \bsco{71.2}{\gain{11.2}} & \bsco{63.6}{\gain{4.5}} & \bsco{67.4}{\gain{7.8}} \\
\bottomrule
\end{tabular}
\vspace{-1 em}
\end{table*}

\section{Experiments}

\begin{table}[!t]
\centering
\footnotesize
\setlength{\tabcolsep}{3.5pt}
\renewcommand{\arraystretch}{1.12}
\caption{
Component analysis on VideoLLaMA2.1-7B-AV.
Starting from direct condition selection, each row adds one component:
the joint safeguard of Eq.~\eqref{eq:risk-set},
uncertainty-aware risk ($\lambda>0$ in Eq.~\eqref{eq:joint-risk}),
and condition rejection of Eq.~\eqref{eq:final-set};
the last row is the complete \method.
JCR is the joint-condition rate, the percentage of samples decoded under $av$.
All values are percentages.
}
\label{tab:ablation}
\begin{tabular}{@{}lcccc@{}}
\toprule
& \multicolumn{2}{c}{CMM}
& \multicolumn{2}{c}{AVHBench} \\
\cmidrule(lr){2-3}
\cmidrule(l){4-5}
Method
& Acc.$\uparrow$
& JCR
& Acc.$\uparrow$
& JCR \\
\midrule
Full-AV
& 73.5
& 100.0
& 77.4
& 100.0\\

Direct condition selection
& 81.1
& 0.7
& 71.9
& 0.0 \\

\quad + Joint safeguard
& 82.0
& 1.6
& 80.1
& 29.5 \\

\quad + Uncertainty risk
& 83.3
& 6.5
& 81.5
& 47.3 \\

\midrule
\quad + Condition rejection (\textbf{\method})
& \textbf{85.7}
& 6.5
& \textbf{81.7}
& 47.3 \\
\bottomrule
\end{tabular}
\vspace{-1 em}
\end{table}

\subsection{Setup}

\paragraph{Models.}
We evaluate \method on three frozen audio-visual backbones. VideoLLaMA2.1-7B-AV~\cite{cheng2024videollama2} is the primary model for the main comparison, the component ablation, and the mechanism analyses. Qwen2.5-Omni-7B~\cite{xu2025qwen25omni} provides a complementary omni-modal architecture, and video-SALMONN~2~\cite{tang2025videosalmonn2} provides a backbone with a markedly weaker audio branch, which stresses the rejection rule. All compared methods operate exclusively at inference time, so every difference in the tables comes from decoding or condition selection rather than from parameter updates.

\paragraph{Datasets.}
We evaluate on two audio-visual hallucination benchmarks with complementary characteristics. From CMM we use the \emph{over-reliance on unimodal priors} split, which contains 1{,}200 binary questions. Many of its samples are answerable from a single sufficient modality, while the remaining modality supplies correlated but potentially misleading cues, which makes CMM well suited to measuring surplus-modality interference. From AVHBench~\cite{kim2024avhbench} we use the binary hallucination subset, giving 146 evaluation samples. This subset is far more sensitive to aggressive reduction and therefore tests whether the joint condition is preserved when a reduced condition would be insufficient. Together the two benchmarks expose both sides of modality-condition mismatch.

\paragraph{Baselines.}
\emph{Full-AV decoding} always conditions on both modalities and is the reference policy for every delta we report. \emph{Direct condition selection} applies the minimum-condition estimator of Eq.~\eqref{eq:sel-belief} on its own, without risk arbitration, without uncertainty-aware risk, and without rejection; it isolates what unguarded reduction achieves. We further compare with VCD~\cite{leng2024vcd}, AVCD~\cite{jung2025avcd}, and MAD~\cite{chung2026madmodalityadaptivedecodingmitigating}, three training-free methods that adjust the answer distribution using predictions obtained under several modality conditions. VCD is defined for vision-language models, so we apply it to the visual stream and mark it VCD* in Table~\ref{tab:main}.

\paragraph{Implementation.}
For each question the frozen model first runs the requirement pass over the four closed-set labels of Eq.~\eqref{eq:extended-z} and forms $\rho_J$ from the constrained first-token scores. When $\rho_J\geq\tau$, \method keeps the joint condition; otherwise a second closed-set pass produces $p^{\mathrm{sel}}$ over $\{a,v,av\}$ and the selected condition follows Eq.~\eqref{eq:final-condition}. We use $\lambda=0.5$ and $\beta_{\mathrm{req}}=\beta_{\mathrm{sel}}=1$ throughout. For VideoLLaMA2.1-7B-AV we use $\tau=0.65$ on CMM and $\tau=0.40$ on AVHBench, reflecting the different joint-dependency density of the two benchmarks, and set the audio acceptance threshold to $\gamma_a=0.5$.

For video-SALMONN~2 the rejection rule of Eq.~\eqref{eq:final-set} is the operative safeguard, since that backbone systematically over-scores the audio-only condition. All models are instructed to emit short binary responses, and accuracy is computed by extracting the first valid \texttt{yes} or \texttt{no} token and comparing it with the ground-truth label.

\subsection{Main Results}

Table~\ref{tab:main} compares \method with Full-AV decoding and representative inference-time baselines across three frozen backbones. \method attains the highest overall accuracy on both benchmarks for all three models. On CMM it improves over the corresponding Full-AV baselines by 12.2, 12.0, and 1.2 points for VideoLLaMA2.1-7B-AV, Qwen2.5-Omni-7B, and video-SALMONN~2. On AVHBench the corresponding gains are 4.3, 9.2, and 7.8 points. Condition-matched generation is therefore not tied to one architecture or one benchmark.

Against MAD, the strongest competing inference-time method in most settings, \method improves CMM overall accuracy by 4.4, 3.3, and 2.9 points on the three backbones, with corresponding AVHBench gains of 2.3, 4.5, and 6.3 points. VCD and AVCD vary substantially across backbones and sometimes fall below Full-AV: AVCD reduces video-SALMONN~2 accuracy on AVHBench by 4.0 points, where \method improves it by 7.8 points. The comparison supports a deliberately narrow claim: on the evaluated backbones, choosing the condition that feeds the final generation pass is more stable than recalibrating logits across branches after fusion.

The category-wise CMM columns show where the gains sit. On Qwen2.5-Omni-7B, \method gains 20.5 and 16.7 points on the visual- and audio-dominant subsets; the language-dominant subset drops by 1.3 points, the one cell in the table where MAD retains an edge, yet overall accuracy still rises by 12.0 points. On VideoLLaMA2.1-7B-AV the gains concentrate on the subsets where Full-AV is weakest, which we analyze below. The smaller but consistent gain on video-SALMONN~2 indicates that the benefit depends partly on the backbone's underlying modality competence, and that \method avoids the severe regressions several contrastive baselines incur on that model.

On AVHBench, \method improves both VDAH and ADVH on all three backbones, by 10.2 points on ADVH for Qwen2.5-Omni-7B and 11.2 points on VDAH for video-SALMONN~2. Gains on both directions show that \method does not suppress one modality globally; risk arbitration retains the joint condition wherever reduced conditioning is estimated to be unsafe.

\subsection{Ablation Study}
\label{sec:ablation}

Table~\ref{tab:ablation} shows that the components of \method address complementary failures. Direct condition selection raises CMM accuracy from 73.5\% to 81.1\% while cutting the joint-condition rate from 100.0\% to 0.7\%, confirming that many CMM questions benefit from dropping a surplus modality. The same variant lowers AVHBench accuracy from 77.4\% to 71.9\% and never selects the joint condition, which is exactly the joint-relation loss that unguarded reduction produces.

Adding the joint safeguard restores AVHBench accuracy to 80.1\% by lifting the joint-condition rate to 29.5\%, while CMM stays almost entirely on reduced conditions. Charging part of the uncertain mass to the under-conditioning side raises CMM and AVHBench further, to 83.3\% and 81.5\%, which shows the value of treating an ambiguous requirement as the higher-cost case. Finally, condition rejection raises CMM accuracy to 85.7\% at an unchanged joint-condition rate, so it corrects unreliable choices inside the reduced-condition set rather than simply retaining more modalities. The complete method exceeds Full-AV decoding by 12.2 points on CMM and 4.3 points on AVHBench.

\begin{figure*}[t]
    \centering
    \includegraphics[width=0.96\textwidth]{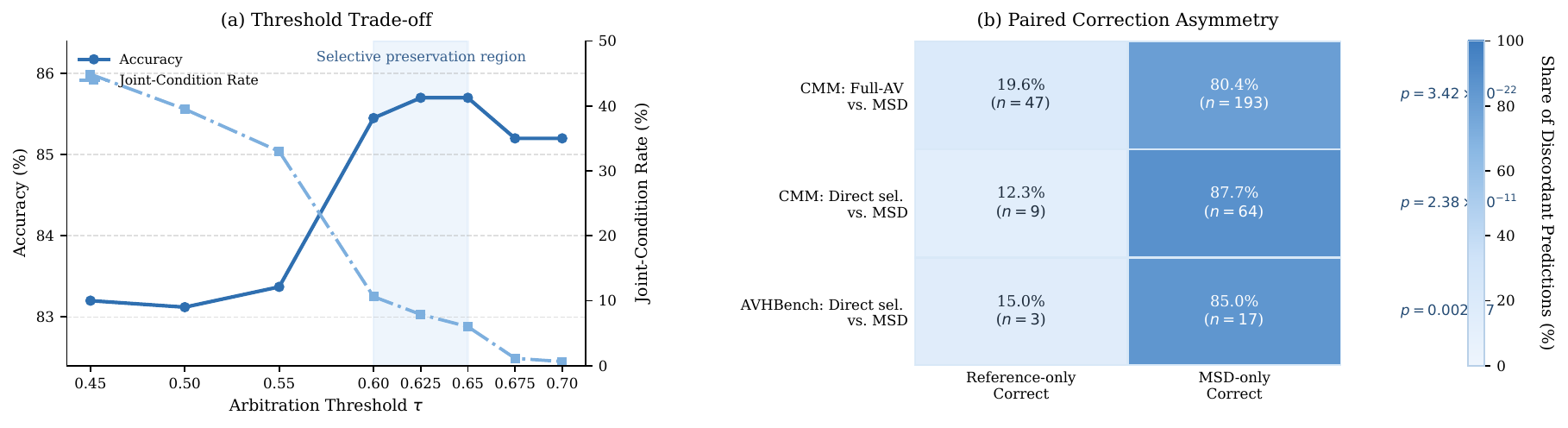}
    \caption{\textbf{Selection and correction behavior of \method.}
    (a) The arbitration threshold $\tau$ trades joint-condition preservation against surplus-modality removal. (b) Paired comparisons show that CMM gains come mainly from correcting Full-AV errors, whereas AVHBench gains come mainly from correcting harmful under-conditioning.}
    \label{fig:analysis}
    \vspace{-1 em}
\end{figure*}

\subsection{Mechanism Analysis}
\label{sec:mechanism}

\paragraph{Selective correction behavior.}
Table~\ref{tab:mechanism} shows that \method improves predictions through selective intervention on the condition rather than through broad perturbation of the output. Full-AV decoding leaves 318 errors on CMM, and \method recovers 193 of them, a 60.69\% recovery rate. Measured against direct condition selection, the complete method preserves 964 of 973 already correct predictions and repairs 64 of 227 errors, a net gain of 55 correct answers. The 99.08\% preservation rate indicates that the joint safeguard reinstates the joint condition only for a limited set of potentially under-conditioned questions, while rejection repairs a further set of unreliable reduced-condition decisions without disturbing the rest.

\begin{table}[t]
\centering
\caption{Mechanism analysis on the 1{,}200 CMM samples with VideoLLaMA2.1-7B-AV. Each denominator is the corresponding reference subset: Full-AV errors, direct-selection correct predictions, or direct-selection errors}
\label{tab:mechanism}
\resizebox{\columnwidth}{!}{%
\begin{tabular}{lcc}
\toprule
Diagnostic & Fraction & Rate (\%) \\
\midrule
Full-AV errors corrected by \method & 193/318 & 60.69 \\
Direct-selection correct predictions preserved & 964/973 & 99.08 \\
Direct-selection errors corrected by \method & 64/227 & 28.19 \\
\bottomrule
\end{tabular}%
}
\end{table}

\paragraph{Threshold trade-off.}
Figure~\ref{fig:analysis}(a) shows that the arbitration threshold controls the trade-off between surplus-modality removal and joint-condition preservation. As $\tau$ rises from 0.45 to 0.65, the joint-condition rate falls from 44.88\% to 6.00\% while CMM accuracy rises from 83.2\% to 85.7\%, so preserving the joint condition too often reintroduces surplus-modality interference on CMM. For $\tau\geq0.675$ the method almost never selects the joint condition and converges to direct condition selection, confirming that the joint condition should be retained selectively rather than uniformly.

\paragraph{Paired correction asymmetry.}
Figure~\ref{fig:analysis}(b) compares discordant predictions under exact McNemar tests. Between Full-AV decoding and \method on CMM, 80.4\% of the 240 discordant samples favor \method (193 versus 47, $p=3.4\times10^{-22}$), so reduction corrects many Full-AV errors. Direct condition selection and \method disagree on only 73 CMM samples, but the disagreement is one-sided: 87.7\% favor \method (64 versus 9, $p=2.4\times10^{-11}$), which is the contribution of condition rejection isolated in Table~\ref{tab:ablation}. On AVHBench the same asymmetry appears for a different reason, with 85.0\% of discordant predictions favoring \method (17 versus 3, $p=0.0026$), where selective joint-condition preservation is what repairs harmful under-conditioning. The two panels match the design intent: on CMM the reduction machinery does the work, on AVHBench the safeguard does.

\paragraph{Category-wise generalization.}
The CMM columns of Table~\ref{tab:main} show that \method improves every hallucination category on VideoLLaMA2.1-7B-AV, by 15.2 points on the visual-dominant subset, 19.2 on the language-dominant subset, and 2.0 on the audio-dominant subset. The gain is therefore not confined to one distractor modality, but it is far from uniform, and it tracks the weakness of the baseline: the audio-dominant subset is where Full-AV is already strongest (80.0\%) and where the least surplus interference is left to remove, whereas the language-dominant subset is where Full-AV is weakest (68.8\%) and the gain is largest. Table~\ref{tab:ablation} locates the responsible component. On CMM, direct condition selection alone already delivers 7.6 of the 12.2 points, so the improvement is driven primarily by minimum-condition selection. On AVHBench the same variant falls 5.5 points \emph{below} Full-AV, and the joint safeguard is what recovers it. The two components are thus not redundant: each carries the benchmark on which the other fails.

\section{Conclusion}

We studied audio-visual hallucination through the lens of modality-condition mismatch. Conditioning every question on both modalities admits surplus-modality interference, while reducing aggressively removes indispensable audio-visual relations, and the two failures cannot be avoided by any fixed policy. \method addresses them with a training-free hierarchical decision: it estimates a model-induced modality requirement, keeps the joint condition when reduction is judged unsafe, and otherwise selects an approximately minimum-sufficient condition for the final answer-generation pass. Across three frozen backbones and two complementary benchmarks, \method improves consistently over Full-AV decoding and over representative inference-time baselines, at the cost of two constrained single-token passes and no change to the answer distribution.

% \paragraph{Limitations.}
% Three limitations bound these results. First, the requirement and selection beliefs are read from constrained token scores of the same frozen model, so they inherit its biases; the rejection rule of Eq.~\eqref{eq:final-set} is a backbone-specific patch for the audio-only case rather than a general calibration. Second, \method commits to one condition per question, so a question that needs different modalities at different points in a long answer is outside its scope, and the evaluation here covers short binary answers only. Third, $\tau$ is chosen per benchmark, which reflects genuine differences in joint-dependency density but leaves open how to set it without benchmark-level supervision. Estimating the arbitration boundary from the requirement belief itself is the natural next step.

\bibliography{aaai2027}

% \appendix
% \section{Reference Examples}


\end{document}